\documentclass[runningheads]{llncs}
\usepackage[T1]{fontenc}
\usepackage{graphicx}
\usepackage{amsmath}
\usepackage{amssymb}
\usepackage{multirow}
\usepackage{array}
\usepackage{tabularx}
\usepackage{booktabs}
\usepackage{makecell}
\begin{document}
\title{Co-occurring Emotion Prototype Learning for Multi-label Emotion Recognition in Conversation}
\titlerunning{CEPL for Multi-label Emotion Recognition in Conversation}

\author{
Xinzheng Wang\inst{1} \and
Dongsheng Hong\inst{1} \and
Chao Chen\inst{2}
\thanks{Corresponding author.}
\and
Yizhe Yang\inst{1} \and
Zexian Yang\inst{1} \and 
Xiangwen Liao\inst{1}
}

\authorrunning{X. Wang et al.}

\institute{
College of Computer and Data Science, Fuzhou University, China \and
School of Computer Science and Technology, Harbin Institute of Technology (Shenzhen), China \\
\email{ chenchao@hit.edu.cn }
}

\maketitle              
\begin{abstract}

Multi-label Emotion Recognition in Conversation aims to identify multiple emotions expressed in each utterance within a conversation.
Existing methods usually treat each emotion as an independent prediction target, paying limited attention to explicit correlations among distinct emotion categories and thus limiting their ability to capture fine-grained relationships in complex multi-emotion expressions.
To address this limitation, we propose CEPL, a framework in which each emotion is formulated as a distinct prototype and each utterance representation is aligned with the prototypes of the emotions it expresses.
To further address the insufficient modeling of correlations among co-occurring emotions, CEPL dynamically estimates emotion correlations from inner-batch co-occurrence patterns and uses them to guide prototype updating.
Experimental results on M3ED, IEMOCAP, and MELD show that CEPL surpasses strong methods, achieving at least average improvements of 2.8\% in Macro-F1 and 2.3\% in Weighted-F1.

\end{abstract}

\section{Introduction}

\textbf{Multi-label Emotion Recognition in Conversation (Multi-label ERC)} aims to identify multiple emotions expressed in each utterance within a conversation~\cite{kang2025beyond}.
By enabling systems to capture users' nuanced emotional states, it benefits real-world applications such as empathetic dialogue systems~\cite{rashkin2019empathetic}, mental health support~\cite{guntuku2017detecting}, and user feedback analysis~\cite{pang2002thumbs}.

\begin{figure}[t]
    \centering
    \includegraphics[width=0.95\linewidth]{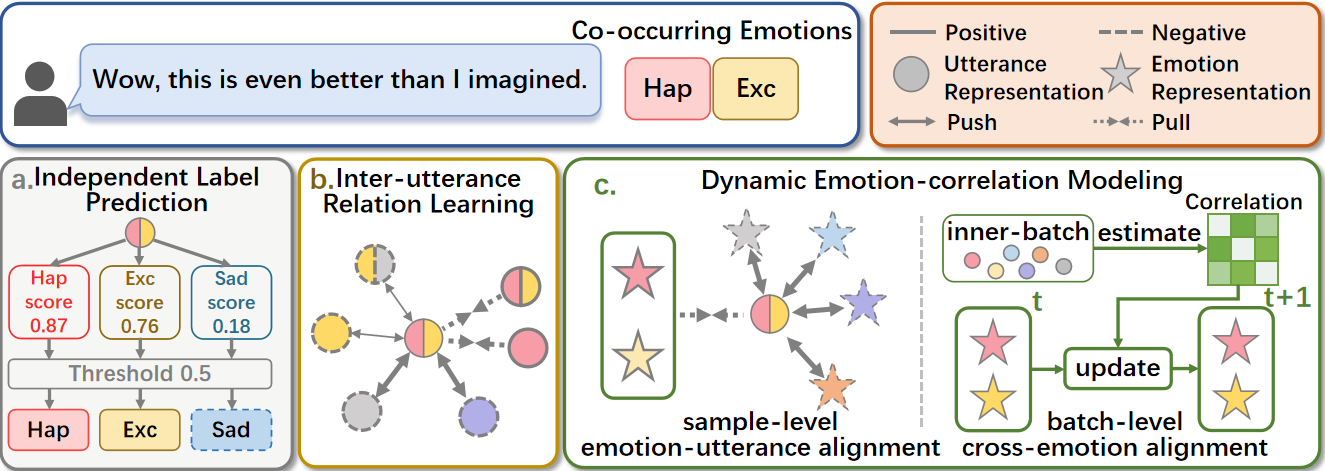}
    \caption{Comparison between existing multi-label ERC methods and CEPL.}
    \label{fig:intro_example}
\end{figure}

Existing multi-label ERC methods typically treat each emotion as an independent prediction target~\cite{anand2023multi,alhuzali2021spanemo}, as illustrated in Fig.~\ref{fig:intro_example}(a), where an utterance is encoded into a representation and each emotion is predicted separately via an independent classifier.
To further leverage relationships among samples, some studies incorporate inter-utterance dependencies using weighted contrastive learning~\cite{su2022contrastive,kang2025beyond}. 
As shown in Fig.~\ref{fig:intro_example}(b), utterances sharing overlapping emotion labels are pulled closer in the representation space, while dissimilar ones are pushed apart.
However, these methods rarely model explicit correlations among distinct emotion categories, as they mainly rely on inter-utterance label overlap to transfer supervision. 
This lack of fine-grained modeling of inter-emotion dependencies may lead to suboptimal recognition performance.

To address this challenge, we propose \textbf{Co-occurring Emotion Prototype Learning} (CEPL), a framework that jointly aligns utterance representations with corresponding emotions while modeling inter-emotion dependencies through emotion co-occurrence relationships.
Specifically, CEPL first builds prototypes to represent different emotion semantics.
To simultaneously align utterance representations with associated emotions and model the dependencies among different emotions, as shown in Fig.~\ref{fig:intro_example}(c), CEPL leverages these prototypes from the following two complementary perspectives. 
\textbf{(1)} 
During model training, CEPL constructs a mixed prototype by aggregating the prototypes of the emotions associated with each utterance and uses it as a contrastive target to guide the corresponding utterance representation. 
\textbf{(2)} 
To further model inter-emotion correlations, CEPL constructs a dynamic emotion correlation matrix from emotion label distributions of individual samples within each batch to model inter-emotion dependencies.
Subsequently, emotion prototypes are refined according to this data-driven emotion co-occurrence structure.

Extensive experiments are conducted on three multi-label ERC datasets, including M3ED~\cite{zhao2022m3ed}, IEMOCAP~\cite{busso2008iemocap} and MELD~\cite{poria2019meld}.
The results demonstrate that CEPL consistently outperforms competitive baselines, achieving average improvements of 2.8\% and 2.3\% in Macro-F1 and Weighted-F1, respectively. 
Additional analyses, including ablation studies and parameter sensitivity analysis, further validate the effectiveness and robustness of CEPL. Moreover, qualitative analyses, such as visualization of utterance representations and case studies, provide further evidence that CEPL effectively captures explicit inter-emotion correlations.
Our main contributions are as follows:

\begin{itemize}
    \item We propose CEPL, a framework that formulates each emotion as a distinct prototype and aligns each utterance representation with the prototypes of its associated emotions.

    \item To further estimate correlations among co-occurring emotions, we dynamically model emotion correlations from inner-batch co-occurrence patterns and use them to guide prototype updating.

    \item Experiments conducted on multiple datasets demonstrate the effectiveness of CEPL over state-of-the-art methods.
\end{itemize}

\section{Related Work}

\subsection{Multi-label Emotion Recognition in Conversation}

General multi-label emotion classification has also explored emotion correlation modeling in independent texts.
Early studies have explored emotion correlation modeling for multi-label emotion prediction through label dependency modeling and emotion correlation learning~\cite{huang2021seq2emo,alhuzali2021spanemo}.
To better capture fine-grained and more stable emotion relationships beyond simple label co-occurrence, recent methods introduce emotion interrelation anchors or incorporate external knowledge~\cite{giannouris2025improving,huang2025metiek}.
Although these methods model emotion correlations, they mainly learn static structures, while such correlations may vary with conversational context and co-occurring emotion combinations.

Compared with general multi-label emotion classification, multi-label ERC remains relatively underexplored. Early studies constructed multi-label emotional dialogue datasets such as MEISD~\cite{firdaus2020meisd} and M3ED~\cite{zhao2022m3ed}. \textit{The Emotion is Not One-hot Encoding}~\cite{lee2022emotion} supplements one-hot labels with automatically constructed grayscale labels to provide more fine-grained emotion supervision. More recently, ML-ERC~\cite{kang2025beyond} extends existing single-label ERC datasets into pseudo multi-label settings and introduces MulWCL based on supervised contrastive learning~\cite{khosla2020supervised} to exploit label overlap among utterances. However, existing methods do not explicitly model correlations among co-occurring emotion categories.

\subsection{Prototype Learning for Emotion Modeling}

Prototype learning commonly represents each category with a learnable or computed prototype, which serves as a category-level representative to guide sample representation learning.
A typical example is prototypical networks, which classify samples according to their distances from class prototypes~\cite{snell2017prototypical}.
Related representation learning methods, such as supervised contrastive learning, further encourage samples from the same class to form compact clusters in the representation space~\cite{khosla2020supervised}.
These methods suggest that category-level representatives can provide useful supervision for learning discriminative representations.

This idea has also been explored in ERC to improve the structure of the emotion representation space. To alleviate the insufficient compactness and separability of emotion representations, SPCL~\cite{song2022spcl} and EACL~\cite{yu2024emotion} introduce category-level guidance into representation learning, where category-level representatives are used to encourage more discriminative emotion representations. More recently, PEMV further constructs proximal emotion mean vectors to improve the spatial distribution of emotion representations~\cite{lin2025pemv}. Although these methods use prototypes or anchors to improve emotion discrimination, they do not specifically address representation guidance for multi-label utterances, nor do they explicitly model correlations among co-occurring emotions.

\section{Problem Definition and Utterance Encoding}

Given a conversation $\mathcal{C}=\{u_i\}_{i=1}^{N}$, the preceding conversational context of the $i$-th utterance $u_i$ is denoted by
$\mathcal{C}_{<i}=\{u_1,\ldots,u_{i-1}\}$.
Each utterance $u_i$ is associated with an emotion set $\mathcal{Y}_i$ drawn from a predefined emotion set $\mathcal{E}$.
The objective of multi-label ERC is to predict the emotion set $\mathcal{Y}_i$ for each utterance $u_i$ based on the utterance itself and its preceding conversational context $\mathcal{C}_{<i}$.

For each utterance $u_i$, we construct a prompt-based input by incorporating its preceding conversational context $\mathcal{C}_{<i}$. The resulting input is encoded by a trainable RoBERTa~\cite{liu2019roberta}, and the hidden state corresponding to the \texttt{[MASK]} token is projected to obtain the utterance representation $\mathbf{r}_i$:
\begin{equation}
\mathbf{r}_i
=
f_{\mathrm{map}}
\left(
\mathrm{RoBERTa}
\left(
\mathcal{C}_{<i};
\mathrm{Prompt}(u_i)
\right)_{\texttt{[MASK]}}
\right).
\end{equation}

\section{Method}

\begin{figure}[t]
    \centering
    \includegraphics[width=\linewidth]{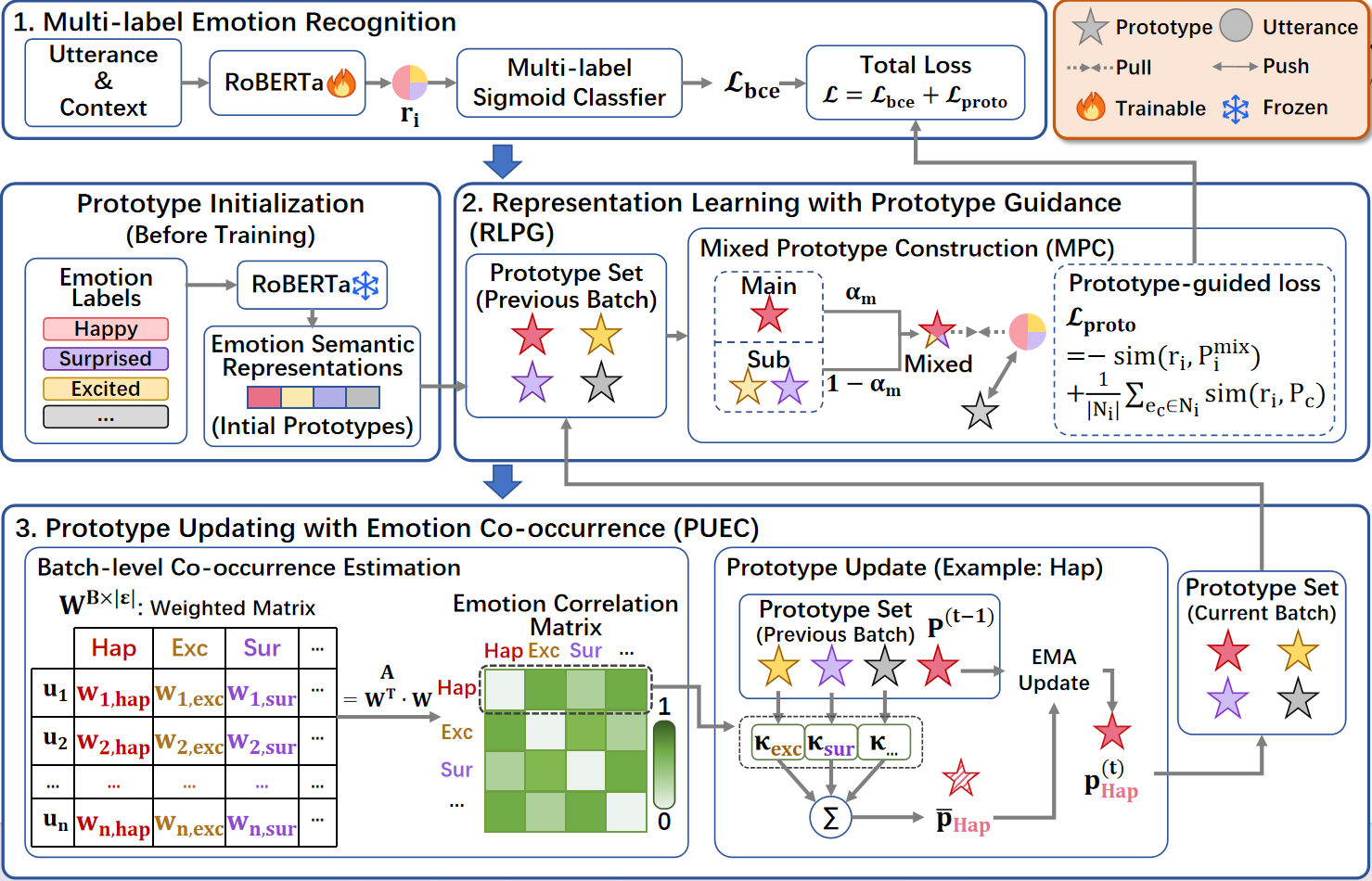}
    \caption{Overview of the proposed CEPL framework.}
    \label{fig:framework}
\end{figure}

As illustrated in Fig.~\ref{fig:framework}, CEPL consists of a multi-label prediction module and two training-stage prototype learning components:

\begin{itemize}
\item \textbf{Multi-label emotion recognition}, which predicts multiple emotions from the utterance and its context.
\item \textbf{Representation learning with prototype guidance (RLPG)}, which improves utterance representations by aligning them with the prototypes of their associated emotions.
\item \textbf{Prototype updating with emotion co-occurrence (PUEC)}, which further refines the emotion prototypes using emotion correlations derived from co-occurrence patterns. 
\end{itemize}

\subsection{Multi-label Emotion Recognition}

Given the utterance representation $\mathbf{r}_i$, CEPL obtains multi-label emotion predictions through a sigmoid classifier:
\begin{equation}
\hat{\mathbf{y}}_i
=
\sigma\left(
f_{\mathrm{cls}}(\mathbf{r}_i)
\right),
\end{equation}
where $\hat{y}_{i,c}$ denotes the predicted probability of emotion $e_c$. During inference, emotions whose probabilities exceed a predefined threshold are selected. The binary cross-entropy loss is used to supervise the predicted probabilities for all emotion categories:
\begin{equation}
\mathcal{L}_{bce}
=
-\frac{1}{|\mathcal{E}|}
\sum_{c=1}^{|\mathcal{E}|}
\left[
y_{i,c}\log \hat{y}_{i,c}
+
(1-y_{i,c})\log(1-\hat{y}_{i,c})
\right],
\end{equation}
where $y_{i,c}\in\{0,1\}$ indicates whether utterance $u_i$ expresses emotion $e_c$.

\subsection{Representation Learning with Prototype Guidance (RLPG)}

To support prototype-guided learning, CEPL defines an emotion prototype set
$\mathcal{P}=\{\mathbf{p}_c \mid e_c \in \mathcal{E}\}$,
where each prototype $\mathbf{p}_c$ represents the category-level semantics of emotion $e_c$. 
For initialization, each emotion label is encoded by a frozen RoBERTa~\cite{liu2019roberta} to obtain its semantic representation, which is then mapped and normalized as the initial prototype. 
The initialized prototype set provides category-level references for mixed prototype construction and is dynamically refined during training.

To align each utterance representation with its associated emotions, CEPL constructs a mixed prototype from the corresponding emotion prototypes.
For each utterance $u_i$, the most dominant emotion in $\mathcal{Y}_i$ is treated as the main emotion, denoted by $e_i^m$, while the remaining emotions form the sub emotion set
$\mathcal{Y}_i^s=\mathcal{Y}_i\setminus\{e_i^m\}$.
CEPL then aggregates the prototypes of the main emotion and sub emotions with different weights to construct the mixed prototype for $\mathbf{r}_i$.
This process is termed mixed prototype construction (MPC).
Formally, the weight for each emotion $e_c \in \mathcal{Y}_i$ is defined as:
\begin{equation}
\label{eq:weight}
w_{i,c} =
\begin{cases}
\alpha_m, & e_c = e_i^m,  \\
\dfrac{1-\alpha_m}{|\mathcal{Y}_i|-1}, & e_c \in \mathcal{Y}_i^s. 
\end{cases}
\end{equation}

Based on these weights, the mixed prototype corresponding to $\mathbf{r}_i$ is constructed as:
\begin{equation}
\mathbf{p}^{mix}_i
=
\sum_{e_c\in\mathcal{Y}_i}
w_{i,c}\mathbf{p}_c .
\end{equation}

After obtaining the mixed prototype, CEPL uses it as a contrastive target to align the corresponding utterance representation with the mixed prototype. Specifically, the utterance representation $\mathbf{r}_i$ is pulled toward its mixed prototype $\mathbf{p}^{mix}_i$ and pushed away from the prototypes of non-occurring emotions.

Accordingly, the prototype guidance loss is formulated as:
\begin{equation}
\mathcal{L}_{proto}
=
-\mathrm{sim}(\mathbf{r}_i,\mathbf{p}^{mix}_i)
+
\frac{1}{|\mathcal{N}_i|}
\sum_{e_c\in\mathcal{N}_i}
\mathrm{sim}(\mathbf{r}_i,\mathbf{p}_c)
,
\end{equation}
where $\mathcal{N}_i=\mathcal{E}\setminus\mathcal{Y}_i$ represents the set of non-occurring emotions for $u_i$, and $\mathrm{sim}(\cdot,\cdot)$ denotes cosine similarity.

\subsection{Prototype Updating with Emotion Co-occurrence (PUEC)}

To incorporate correlations among co-occurring emotions into the emotion prototypes, CEPL dynamically estimates these correlations from inner-batch co-occurrence patterns and uses them to update the emotion prototypes.
For a training batch $\mathcal{B}=\{u_b\}_{b=1}^{B}$, $B=|\mathcal{B}|$ denotes the batch size.

To estimate emotion correlations within a training batch, CEPL organizes the sample-wise emotion weights into a batch weight matrix
$\mathbf{W}=[w_{i,c}] \in \mathbb{R}^{B\times|\mathcal{E}|}$,
where each row represents an utterance, each column represents an emotion category, and $w_{i,c}$ is defined in Eq.~(\ref{eq:weight}).

By aggregating the sample-wise emotion weights across utterances, CEPL further quantifies inter-emotion co-occurrence:
\begin{equation}
\mathbf{A} = \mathbf{W}^{\top}\mathbf{W},
\end{equation}
where $\mathbf{A}\in\mathbb{R}^{|\mathcal{E}|\times|\mathcal{E}|}$, and $[\mathbf{A}]_{c,j}$ represents the weighted co-occurrence strength between emotions $e_c$ and $e_j$ within the current batch.

For each emotion $e_c$, the $c$-th row of $\mathbf{A}$ is normalized and used to aggregate the previous emotion prototypes:
\begin{equation}
\kappa_{c,j}
=
\frac{
[\mathbf{A}]_{c,j}
}{
\sum_{k\neq c} [\mathbf{A}]_{c,k}
},
\quad
\bar{\mathbf{p}}_{c}
=
\sum_{j\neq c}
\kappa_{c,j}
\mathbf{p}^{(t-1)}_{j}, 
\end{equation}
where $\kappa_{c,j}$ is the normalized co-occurrence weight between $e_c$ and $e_j$, and $\bar{\mathbf{p}}_{c}$ is obtained by aggregating the prototypes of emotions that co-occur with $e_c$.

The emotion prototype is subsequently updated using an exponential moving average (EMA):
\begin{equation}
\label{eq:ema_update}
\mathbf{p}^{(t)}_{c}
=
\mu\mathbf{p}^{(t-1)}_{c}
+
(1-\mu)\bar{\mathbf{p}}_{c},
\end{equation}
where $\mu$ is the EMA coefficient for prototype updating. This iterative update allows the emotion prototypes to adapt to the changing co-occurrence patterns during training, and the updated prototypes are used in subsequent batches.

\subsection{Training Objective and Iterative Optimization}

The training objective of CEPL combines multi-label emotion prediction with representation learning under prototype guidance:
\begin{equation}
\label{eq:overall_loss}
\mathcal{L}
=
\lambda_1 \mathcal{L}_{bce}
+
\lambda_2 \mathcal{L}_{proto},
\end{equation}
where $\mathcal{L}_{bce}$ supervises multi-label emotion prediction, $\mathcal{L}_{proto}$ provides prototype guidance for utterance representation learning, and $\lambda_1$ and $\lambda_2$ are the weighting coefficients for the two loss terms.

CEPL is trained iteratively through two alternating steps for each training batch. First, the emotion prototypes are fixed while the model parameters are optimized by minimizing $\mathcal{L}$. Then, the model parameters are fixed while the emotion prototypes are updated using the emotion co-occurrence relationships estimated from the current batch. The updated prototypes are subsequently used for representation learning in the next batch. Through this iterative process, representation learning with prototype guidance and prototype updating with emotion co-occurrence are alternately performed throughout training.




\section{Experiments}

\subsection{Experimental Setup}
\paragraph{Datasets.}
We conduct experiments on three multi-label ERC datasets: M3ED~\cite{zhao2022m3ed}, IEMOCAP~\cite{busso2008iemocap}, and MELD~\cite{poria2019meld}. 
Following existing multi-label ERC settings~\cite{kang2025beyond}, MELD and IEMOCAP are extended with multi-label annotations.

\paragraph{Baselines.}
We compare CEPL with representative ERC and multi-label ERC baselines, including DAG-ERC~\cite{shen2021dagerc}, MPLP~\cite{zhang2023mimicking}, SACL~\cite{hu2023sacl}, EACL~\cite{yu2024emotion}, ProEmoTrans~\cite{peng2025proemotrans}, and ML-ERC~\cite{kang2025beyond}. 
For a fair comparison, all methods are adapted to the same multi-label ERC setting.

\paragraph{Evaluation Metrics.}
We use Macro-F1 and Weighted-F1 to evaluate performance under imbalanced emotion distributions~\cite{sokolova2009systematic}. AUC (Area Under the ROC Curve) assesses the discriminative ability of prediction scores~\cite{fawcett2006introduction}, while Hamming Loss measures the proportion of incorrectly predicted labels in multi-label classification~\cite{tsoumakas2007multi}. Higher Macro-F1, Weighted-F1, and AUC values indicate better performance, whereas a lower Hamming Loss is preferred.

\paragraph{Implementation Details.}
We adopt RoBERTa-large~\cite{liu2019roberta} as the utterance encoder. The loss weights $\lambda_1$ and $\lambda_2$ in Eq.~(\ref{eq:overall_loss}) are set to 0.35 and 0.1, respectively. For prototype learning, the main-emotion weight $\alpha_m$ in Eq.~(\ref{eq:weight}) is set to 0.8, while the EMA coefficient $\mu$ in Eq.~(\ref{eq:ema_update}) is set to 0.9.

\subsection{Main Results}
\label{sec:results}

To evaluate the overall effectiveness of CEPL, we compare it with representative baselines on three multi-label ERC datasets. Table~\ref{tab:main_results} shows that CEPL achieves the best performance across all four metrics on all three datasets, obtaining the highest Macro-F1, Weighted-F1, and AUC and the lowest Hamming Loss.

The F1 improvements mainly benefit from sample-level prototype-guided alignment, which constructs a mixed prototype from co-occurring emotions and aligns each utterance representation with its relevant emotions.

The AUC and Hamming Loss results further support prototype updating with inner-batch emotion co-occurrence, as the updated prototypes better distinguish occurring emotions from non-occurring ones and reduce label errors.

\begin{table}[t]
\caption{Main results on multi-label ERC datasets. The best results are marked in \textbf{bold}. $\uparrow$ indicates a higher value is better, and $\downarrow$ indicates a lower value is better.}
\label{tab:main_results}
\centering
\small
\renewcommand{\arraystretch}{1.08}

\begin{tabular*}{\textwidth}{@{\extracolsep{\fill}}llcccc@{}}
\toprule
Dataset & Models & Macro-F1$\uparrow$ & Weighted-F1$\uparrow$ & AUC$\uparrow$ & Hamming Loss$\downarrow$ \\
\midrule

\multirow{7}{*}{M3ED}
& DAG-ERC      & 0.444 & 0.532 & 0.786 & 0.175 \\
& ProEmoTrans  & 0.282 & 0.418 & 0.713 & 0.152 \\
& MPLP         & 0.445 & 0.546 & 0.821 & 0.150 \\
& SACL         & 0.329 & 0.450 & 0.752 & 0.157 \\
& EACL         & 0.425 & 0.505 & 0.828 & 0.288 \\
& ML-ERC       & 0.451 & 0.561 & 0.813 & 0.155 \\
& CEPL         & \textbf{0.478} & \textbf{0.585} & \textbf{0.829} & \textbf{0.145} \\

\midrule

\multirow{7}{*}{IEMOCAP}
& DAG-ERC      & 0.639 & 0.654 & 0.900 & 0.157 \\
& ProEmoTrans  & 0.482 & 0.511 & 0.822 & 0.191 \\
& MPLP         & 0.661 & 0.674 & 0.919 & 0.128 \\
& SACL         & 0.615 & 0.639 & 0.875 & 0.154 \\
& EACL         & 0.583 & 0.591 & 0.922 & 0.275 \\
& ML-ERC       & 0.682 & 0.686 & 0.915 & 0.135 \\
& CEPL         & \textbf{0.696} & \textbf{0.714} & \textbf{0.927} & \textbf{0.127} \\

\midrule

\multirow{7}{*}{MELD}
& DAG-ERC      & 0.428 & 0.585 & 0.796 & 0.141 \\
& ProEmoTrans  & 0.445 & 0.607 & 0.813 & 0.119 \\
& MPLP         & 0.443 & 0.641 & 0.839 & 0.171 \\
& SACL         & 0.379 & 0.568 & 0.782 & 0.131 \\
& EACL         & 0.421 & 0.562 & 0.836 & 0.253 \\
& ML-ERC       & 0.480 & 0.621 & 0.829 & 0.134 \\
& CEPL         & \textbf{0.523} & \textbf{0.658} & \textbf{0.852} & \textbf{0.114} \\

\bottomrule
\end{tabular*}

\end{table}

\subsection{Ablation Study}

To verify the effectiveness of each component in the CEPL framework, we conduct ablation experiments with the following variants:

\begin{itemize}
    \item \textbf{w/o MPC}: replaces the proposed mixed prototype construction with uniform averaging over the prototypes of all co-occurring emotions.
    
    \item \textbf{w/o PUEC}: removes prototype updating with emotion co-occurrence and keeps the emotion prototypes fixed after initialization.
    
    \item \textbf{w/o RLPG}: removes representation learning with prototype guidance, including mixed prototype construction and the prototype guidance loss.
\end{itemize}

As shown in Table~\ref{tab:ablation}, removing each proposed component generally results in lower F1 scores. The results of \textbf{w/o MPC} show that assigning different weights to the main emotion and sub emotions benefits mixed prototype construction. 
The performance degradation of \textbf{w/o PUEC} demonstrates that correlations among co-occurring emotions provide useful guidance for prototype updating. 
Moreover, the lower performance of \textbf{w/o RLPG} confirms that sample-level prototype-guided alignment provides effective guidance for utterance representation learning. Overall, these results validate the contribution of each component in the CEPL framework.

\begin{table}[t]
\caption{Ablation results.}
\label{tab:ablation}

\centering
\small

\setlength{\tabcolsep}{6pt}
\renewcommand{\arraystretch}{1.08}

\begin{tabular*}{\textwidth}{@{\extracolsep{\fill}}llcccc@{}}
\toprule
Dataset & Models & Macro-F1$\uparrow$ & Weighted-F1$\uparrow$ & AUC$\uparrow$ & Hamming Loss$\downarrow$ \\
\midrule

\multirow{4}{*}{M3ED}
& CEPL & \textbf{0.478} & \textbf{0.585} & \textbf{0.829} & \textbf{0.145} \\
& w/o MPC & 0.466 & 0.576 & 0.827 & 0.149 \\
& w/o PUEC & 0.471 & 0.571 & 0.828 & 0.152 \\
& w/o RLPG & 0.455 & 0.562 & 0.825 & 0.153 \\

\midrule

\multirow{4}{*}{IEMOCAP}
& CEPL & \textbf{0.696} & \textbf{0.714} & \textbf{0.927} & \textbf{0.127} \\
& w/o MPC & 0.691 & 0.709 & 0.926 & 0.129 \\
& w/o PUEC & 0.693 & 0.711 & 0.926 & 0.128 \\
& w/o RLPG & 0.690 & 0.708 & \textbf{0.927} & 0.130 \\

\midrule

\multirow{4}{*}{MELD}
& CEPL & \textbf{0.523} & \textbf{0.658} & \textbf{0.852} & 0.114 \\
& w/o MPC & 0.515 & 0.653 & 0.850 & \textbf{0.112} \\
& w/o PUEC & 0.518 & 0.653 & \textbf{0.852} & 0.116 \\
& w/o RLPG & 0.521 & 0.656 & \textbf{0.852} & 0.114 \\

\bottomrule
\end{tabular*}

\end{table}

\subsection{Analysis of Emotion Relation Estimation}

To further verify the effectiveness of batch-level emotion relation estimation, we compare it with a global-level variant that constructs a fixed relation matrix from the entire training set.

As shown in Table~\ref{tab:relation_level}, the batch-level strategy consistently outperforms the global-level variant on all three datasets. A fixed global matrix applies averaged emotion relations to every mini-batch, which may introduce correlations unsupported by the current samples. In contrast, batch-level estimation derives emotion relations from the current mini-batch, providing more adaptive guidance for prototype updating.

\begin{table}[t]
\centering
\caption{Comparison of batch-level and global-level emotion relation estimation.}
\label{tab:relation_level}

\small
\setlength{\tabcolsep}{5pt}

\begin{tabular}{llcccc}
\toprule
Dataset & Setting & Macro-F1$\uparrow$ & Weighted-F1$\uparrow$ & AUC$\uparrow$ & Hamming Loss$\downarrow$ \\
\midrule

\multirow{2}{*}{M3ED}
& \textbf{Batch-level} & \textbf{0.478} & \textbf{0.585} & \textbf{0.829} & \textbf{0.145} \\
& Global-level & 0.467 & 0.575 & 0.827 & 0.152 \\

\midrule

\multirow{2}{*}{IEMOCAP}
& \textbf{Batch-level} & \textbf{0.696} & \textbf{0.714} & \textbf{0.927} & \textbf{0.127} \\
& Global-level & 0.689 & 0.707 & 0.925 & 0.129 \\

\midrule

\multirow{2}{*}{MELD}
& \textbf{Batch-level} & \textbf{0.523} & \textbf{0.658} & \textbf{0.852} & \textbf{0.114} \\
& Global-level & 0.512 & 0.646 & 0.850 & 0.116 \\

\bottomrule
\end{tabular}

\end{table}

\subsection{Parameter Analysis}

\paragraph{Effect of the main-emotion weight.}
We first analyze the effect of the main-emotion weight $\alpha_m$ on M3ED by varying it from 0.5 to 0.9 with a step size of 0.1.

As shown in Table~\ref{tab:param_alpha}, CEPL achieves the best overall performance at $\alpha_m=0.8$. A smaller $\alpha_m$ underemphasizes the main emotion, whereas a larger value limits the contribution of sub emotions, indicating that a proper balance between them is beneficial for modeling co-occurring emotions.

\begin{table}[t]
\caption{Effect of the main-emotion weight $\alpha_m$ on M3ED.}
\label{tab:param_alpha}

\centering
\small
\setlength{\tabcolsep}{6pt}
\renewcommand{\arraystretch}{1.08}

\begin{tabular*}{\textwidth}{@{\extracolsep{\fill}}ccccc@{}}
\toprule
$\alpha_m$ & Macro-F1$\uparrow$ & Weighted-F1$\uparrow$ & AUC$\uparrow$ & Hamming Loss$\downarrow$ \\
\midrule
0.5 & 0.466 & 0.576 & 0.827 & 0.149 \\
0.6 & 0.471 & 0.581 & 0.827 & 0.147 \\
0.7 & 0.467 & 0.569 & 0.827 & 0.154 \\
0.8 & \textbf{0.478} & \textbf{0.585} & \textbf{0.829} & \textbf{0.145} \\
0.9 & 0.467 & 0.575 & 0.828 & 0.149 \\
\bottomrule
\end{tabular*}

\end{table}

\paragraph{Effect of the decision threshold.}
We further analyze the effect of the sigmoid decision threshold $\tau$ used for multi-label inference. Specifically, $\tau$ is varied from 0.20 to 0.40 in increments of 0.05 on M3ED, IEMOCAP, and MELD.

As shown in Table~\ref{tab:param_threshold}, the best overall performance is achieved at $\tau=0.30$ on M3ED and MELD, and at $\tau=0.35$ on IEMOCAP. Although larger thresholds can further reduce Hamming Loss, they tend to decrease F1 scores. Therefore, we set $\tau=0.30$ for M3ED and MELD and $\tau=0.35$ for IEMOCAP.

\begin{table}[t]
\centering
\caption{Effect of the decision threshold $\tau$ on different datasets.}
\label{tab:param_threshold}

\small
\setlength{\tabcolsep}{6pt}

\begin{tabular}{lccccc}
\toprule
Dataset & $\tau$ & Macro-F1$\uparrow$ & Weighted-F1$\uparrow$ & AUC$\uparrow$ & Hamming Loss$\downarrow$ \\
\midrule

\multirow{5}{*}{M3ED}
& 0.20 & 0.461 & 0.559 & 0.827 & 0.180 \\
& 0.25 & 0.468 & 0.572 & 0.827 & 0.162 \\
& \textbf{0.30} & \textbf{0.478} & \textbf{0.585} & \textbf{0.829} & 0.145 \\
& 0.35 & 0.469 & 0.580 & 0.827 & 0.143 \\
& 0.40 & 0.466 & 0.568 & 0.828 & \textbf{0.140} \\

\midrule

\multirow{5}{*}{IEMOCAP}
& 0.20 & 0.670 & 0.686 & 0.924 & 0.148 \\
& 0.25 & 0.677 & 0.698 & 0.924 & 0.136 \\
& 0.30 & 0.684 & 0.701 & 0.925 & 0.132 \\
& \textbf{0.35} & \textbf{0.696} & \textbf{0.714} & \textbf{0.927} & 0.127 \\
& 0.40 & 0.676 & 0.697 & 0.926 & \textbf{0.119} \\

\midrule

\multirow{5}{*}{MELD}
& 0.20 & 0.508 & 0.644 & 0.851 & 0.139 \\
& 0.25 & 0.515 & 0.652 & 0.851 & 0.124 \\
& \textbf{0.30} & \textbf{0.523} & \textbf{0.658} & \textbf{0.852} & 0.114 \\
& 0.35 & 0.516 & 0.653 & \textbf{0.852} & 0.110 \\
& 0.40 & 0.506 & 0.650 & \textbf{0.852} & \textbf{0.107} \\

\bottomrule
\end{tabular}

\end{table}

\subsection{Visualization Analysis}

\begin{figure}[t]
    \centering
    \includegraphics[width=0.95\linewidth]{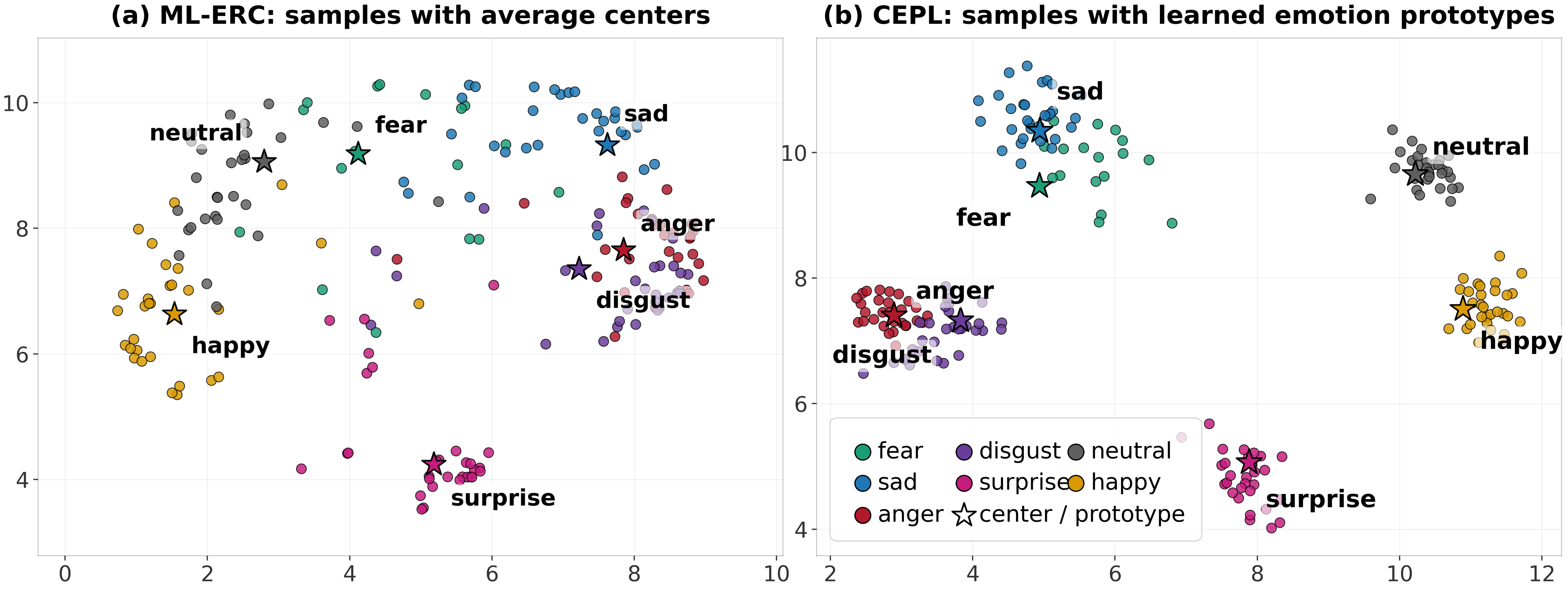}
    \caption{UMAP visualization of utterance representations from ML-ERC and CEPL.}
    \label{fig:visualization}
\end{figure}

To examine whether CEPL learns more discriminative utterance representations, we visualize the representation distributions of ML-ERC and CEPL on M3ED. As shown in Fig.~\ref{fig:visualization}, each utterance representation is projected into a two-dimensional space using UMAP~\cite{mcinnes2018umap}. 
Each point denotes an utterance, with its color indicating the main emotion. The stars represent the average class centers for ML-ERC and the learned emotion prototypes for CEPL.

Compared with ML-ERC, CEPL produces a more compact representation space, where samples with the same main emotion are better clustered and emotion prototypes are closer to their corresponding regions. 
Meanwhile, related emotions remain close, indicating that CEPL improves emotion compactness while preserving inter-emotion relations.

\subsection{Case Study}

To examine whether CEPL can better model the composition of co-occurring emotions, Table~\ref{tab:case_study} presents two representative cases. In both cases, ML-ERC correctly identifies the main emotion but confuses the accompanying sub emotion, whereas CEPL recognizes the complete emotion combination. This indicates that CEPL can preserve the dominant emotion while better distinguishing subtle sub emotions through co-occurring emotion modeling.

\begin{table}[t]
\caption{Case study of ML-ERC and CEPL. Bold labels denote main emotions.}
\label{tab:case_study}

\centering
\footnotesize
\setlength{\tabcolsep}{4pt}
\renewcommand{\arraystretch}{1.2}

\begin{tabular}{
>{\centering\arraybackslash}m{0.5cm}
>{\raggedright\arraybackslash}m{5.0cm}
>{\centering\arraybackslash}m{2.4cm}
>{\centering\arraybackslash}m{1.4cm}
>{\centering\arraybackslash}m{1.4cm}
}

\toprule
No. & Utterance & \shortstack{Ground Truth} & ML-ERC & CEPL \\
\midrule

1 &
\shortstack[l]{No way! You still haven't passed?\\You're graduating soon!} &
\shortstack[c]{\textbf{surprise}\\sad} &
\shortstack[c]{\textbf{surprise}\\anger} &
\shortstack[c]{\textbf{surprise}\\sad} \\

\midrule

2 &
\shortstack[l]{It has been over a month.\\Tell me, what have you actually done?} &
\shortstack[c]{\textbf{anger}\\disgust} &
\shortstack[c]{\textbf{anger}\\sad} &
\shortstack[c]{\textbf{anger}\\disgust} \\

\bottomrule

\end{tabular}

\end{table}

\section{Conclusion}

In this paper, we propose CEPL for multi-label emotion recognition in conversation.
CEPL leverages co-occurring emotions to guide utterance representation learning and further models dynamic correlations among emotions to distinguish varying association strengths in multi-emotion expressions.
Experiments on multiple multi-label ERC datasets demonstrate the effectiveness of CEPL.

\begin{credits}
\subsubsection{\ackname} 
This work was supported by the National Natural Science Foundation of China (No. 62476060). 
We appreciate the constructive comments of all coworkers, who contributed significantly to the development of this article.
\end{credits}

%
%
%
\bibliographystyle{splncs04}
%

\end{document}